\documentclass{article}
\usepackage{iclr/iclr2027_conference,times}

\usepackage{amsmath,amssymb,amsthm,mathtools}
\usepackage{microtype}
\usepackage{xcolor}
\usepackage{aliascnt}
\usepackage{hyperref}
\usepackage{url}
\usepackage{booktabs}

\usepackage{algorithm}
\usepackage{algpseudocode}
\floatname{algorithm}{Algorithm}

\newtheorem{theorem}{Theorem}
\newaliascnt{proposition}{theorem}
\newtheorem{proposition}[proposition]{Proposition}
\aliascntresetthe{proposition}
\newaliascnt{lemma}{theorem}
\newtheorem{lemma}[lemma]{Lemma}
\aliascntresetthe{lemma}
\newaliascnt{corollary}{theorem}
\newtheorem{corollary}[corollary]{Corollary}
\aliascntresetthe{corollary}
\newaliascnt{remark}{theorem}
\newtheorem{remark}[remark]{Remark}
\aliascntresetthe{remark}

\def\equationautorefname~#1\null{Equation~(#1)\null}

\newcommand{\E}{\mathbb{E}}
\newcommand{\R}{\mathbb{R}}
\newcommand{\V}{\mathcal{V}}

\newcommand{\eps}{\varepsilon}
\newcommand{\cL}{\mathcal{L}}

\newcommand{\cP}{\mathcal{P}}
\newcommand{\TV}{d_{\mathrm{TV}}}
\newcommand{\rd}{\mathrm{d}}
\DeclareMathOperator{\Var}{Var}
\DeclareMathOperator{\Cov}{Cov}
\DeclareMathOperator{\Unif}{Unif}
\DeclareMathOperator{\kl}{KL}
\DeclareMathOperator{\sign}{sign}

\DeclareMathOperator{\argmax}{argmax}
\newcommand{\KL}[2]{\kl\left( #1 \Vert #2 \right)}

\newcommand{\wiki}{\texttt{WikiText-103}}
\newcommand{\WP}{\texttt{WritingPrompts}}

\title{Efficient Calibration via Rejection Sampling}
\author{Yahel Uffenheimer \& Omri Weinstein
\\ Hebrew University of Jerusalem \\ \texttt{yahelo@cs.huji.ac.il}}

\iclrfinalcopy

\begin{document}
\maketitle

\begin{abstract}
\emph{Exponential Tilting} (ET) is a classical technique for model calibration, alignment and reward maximization. For a given statistic (reward) function $f$, ET transforms a base model distribution $Q$ via the multiplicative update rule 
$Q^\alpha \propto Q\cdot \exp(\alpha \cdot f)$. 
Braverman et al. (ICML 2020) showed that fitting $\alpha$ to minimize cross-entropy loss against some reference distribution, ensures the tilted model does not lose quality, while maximizing the \emph{average} value of $f$.
Unfortunately, ET has a prohibitive computational cost of  computing the normalizing partition function, requiring multiple forward passes to evaluate $f$ on the full support of tokens, which renders this technique impractical in the auto-regressive LLM setup. 

We propose a natural, highly efficient algorithm for implicitly sampling from the tilted distribution via rejection-sampling, which dramatically reduces the query access to the tilted model and avoids computing the normalizing partition function altogether. We demonstrate the efficiency of our technique in theory and practice, by  
analyzing the expected query count and upper bounding it in terms of the cross-entropy distance to the base model and the ``variance" of $f$.   
We then corroborate our bounds on small-size LLMs (Qwen2.5, Qwen3 and SmolLM3), applying our approach to the substantive case study of \emph{entropy calibration} of LLMs (Cao et al., NeurIPS 2025). Our experiments show improvement in entropy miscalibration in base models, while incurring 10--30\% additional sampling attempts due to rejections. Our bounds predict that this overhead decreases as models become more capable.
\end{abstract}

\begin{figure}[H]
    \centering
    \includegraphics[width=1\linewidth]{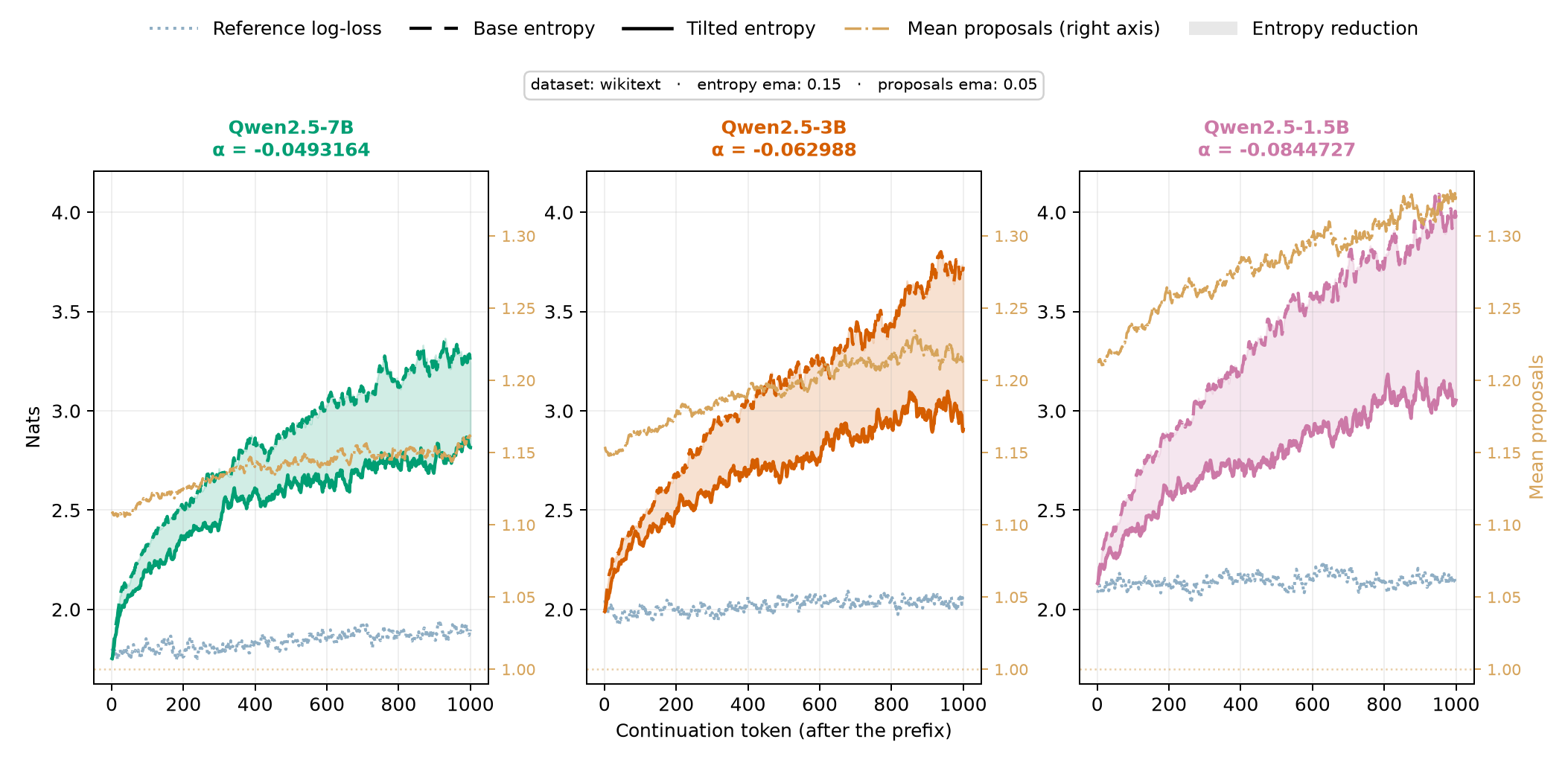}
    \caption{Entropy miscalibration in Qwen2.5 models. The $x$-axis shows the generation step. The left $y$-axis shows the average next-token entropy of the model for each step, over responses generated by the model. The dashed line shows the base model, while the full line shows the tilted model. The right $y$-axis shows the average number of proposals per token. The reference log-loss shows the average surprisal of the model over real responses, for each step.}
    \label{fig:qwen2.5}
\end{figure}

\section{Introduction}
A basic notion in machine learning is statistical calibration: if $Q$ is our model and $P$ is the reference latent distribution, a calibrated model should satisfy $\Pr_{x\sim Q}[f(x)=v]=\Pr_{x\sim P}[f(x)=v]$ for every statistic $f$ and value $v\in \R$. A more modest (but tractable) objective is  \emph{moment-matching}, i.e., $\E_Q[f]=\E_P[f]$, which we henceforth call \emph{$f$-calibration}. \citet{braverman2020calibration} have shown that a simple--yet intractable--solution exists, given by an \emph{exponential tilt} (ET) of the base model. More precisely, define the $\alpha$-ET of a model $Q$ as $Q^{\alpha}(x)=Q(x)\exp(\alpha f(x)) / {Z(\alpha)}$ where $Z(\alpha)=\sum_{y}Q(y)\exp(\alpha f(y))$ is the partition function (the sum is over the domain of $Q$). By minimizing the cross-entropy (CE) of $Q^{\alpha}$ against the reference distribution $P$, a value $\alpha_*$ is chosen so that $Q^{\alpha_*}$ is also a better model (in the sense of better CE error) and satisfies moment-matching.

Thus, calibration (in the sense of moment-matching) offers a way to overcome one of the prominent trade-offs that appear in the literature: the \emph{quality--diversity} tradeoff. In sampling methods, such as temperature scaling \citep{temp-sampling}, top-$k$ \citep{top-k-sampling, top-k-sampling-foundations}, top/min-$p$ \citep{top-p-sampling, min-p-sampling}, $\eta$-sampling \citep{eta-sampling}, selective \citep{selective-sampling} or top-H \citep{top-H-sampling} to mention a few -- the probability mass is truncated or sharpened, thus reducing diversity to achieve better quality responses. Similarly, in many post-training reward-based alignment techniques, such as RLHF \citep{rlhf-diversity,rlhf}, KL-regularized RL \citep{mode-collapse} or instruction tuning \citep{instruction-tuning}, to mention a few -- the diversity of results is compromised in order to increase performance in certain tasks. See further discussion in the related work section.

If quality is measured by the statistic $f$ and diversity is measured by the CE error (measuring how well the model covers the reference distribution), then calibration is a clear method to increase quality without compromising diversity. We stress that $f$ can be viewed as a reward function too, and under certain conditions which we discuss in \autoref{app:reward-interpretation}, calibration can be viewed as reward maximization. Thus, making calibration tractable might be useful in reward maximization tasks as well.

The problem that remains open is the \textbf{computational efficiency} of ET, and specifically computing the partition function. For example, in the auto-regressive language model setup, the model's domain is the vocabulary $\V$, usually consisting of tens of thousands of tokens. Computing $f$ for all tokens might be prohibitive, if it cannot be computed at once in parallel. For example, consider the problem of entropy calibration, where $f(w)=H(Q(\cdot \mid w))$ is the next-token-entropy of the model $Q$ after appending the token $w\in \V$ to the current prefix. Computing $f(w)$ requires a forward pass of $Q$ with $w$ appended to the input, making the cost of computing $Z(\alpha)$ insurmountable.

We note that unlike standard post-training techniques, calibration offers a non-invasive and dynamic way to alter the model's behavior at inference time. Thus, allowing efficient access to the ET model at inference time opens up many possibilities for advanced alignment algorithms (including personalization).

\subsection{Our Contributions}
Our main contribution is showing that a very simple and well known algorithm --- \emph{rejection sampling} --- offers an efficient and practical $f$-calibration algorithm, under light conditions that we expect to hold in real-world scenarios. We propose using \emph{rejection sampling} \citep{rejection-sampling} to sample from the \emph{exact} ET distribution while avoiding computing the partition function. We analyze the method in the context of $f$-calibration and characterize the expected number of evaluations of $f$ needed to generate an exact ET sample, relating it to the \emph{tilting magnitude} \(|\alpha|\) and the distribution of $f$'s values.

To complement our analysis, we show that our approach works well in practice, for the problem of \emph{entropy-calibration}. Following \citet{val25}, which showed entropy miscalibration in popular pre-trained models (base models), we test our approach on a similar setup and show that it produces entropy calibrated models, while incurring roughly 10--30\% additional sampling attempts due to rejections. We test our approach on the Qwen2.5 \citep{qwen2.5} model family (1.5B, 3B, 7B), the Qwen3 \citep{qwen3} model family (1.7B, 4B, 8B), and SmolLM3-3B \citep{smol} model.

\subsection{Paper Organization}

In \autoref{sec:related-work} we examine related work. In \autoref{sec:pre} we go over preliminaries for the calibration technique. In \autoref{sec:exact-rejection} we present our approach and analyze it. In \autoref{sec:experiments} we present our experimental results. We finish with a discussion in \autoref{sec:discussion}.

\section{Related Work}\label{sec:related-work}
\citet{braverman2020calibration} introduce and study $f$-moment-matching calibration, and show that entropy might be miscalibrated even though KL divergence and CE are small. Their basic observation is that the KL-divergence doesn't provide control over the value of a bounded function, hence possibly allowing moments mismatch. \citet{val25} show entropy miscalibration persists in modern models and fit scaling laws that suggest scale does not solve miscalibration. They also show how instruction-tuning \citep{instruction-tuning} and temperature scaling \citep{temp-sampling} fix miscalibration (or create an opposite problem, of too-low entropy), at the cost of diversity.

\citet{braverman2020calibration} also show calibration can be resolved by exponential tilting (ET). ET can be viewed as the minimal intervention that matches $f$-moments while keeping the level sets of the distribution unchanged, which makes it the natural solution.

Furthermore, ET is also a fundamental alignment technique, and has been used in multiple prior works. It is the solution to RL algorithms, when restricted to a KL-trust-region \citep{peters2010reps, khalifa, dm, rl-with-kl}, where the optimization problem is finding a model $R$ maximizing a reward $\E_{c\sim R}[f(c)]$ subject to $\KL{R}{Q}\le \eps$, where $Q$ is the base model. In the contextual bandits literature \citep{CS04}, it is known that ET is the unique optimal solution to the constrained KL-minimization problem, which is finding a model $R$ minimizing $\KL{R}{Q}$ subject to moment-matching $\E_R[f]=\E_P[f]$ (against a reference distribution).
Since the partition function is expensive to compute, different methods and assumptions have been used to work around the exponential tilt. We elaborate on this in \autoref{app:related-work}.

Rejection sampling \citep{rejection-sampling} has been used in this context by \citet{google-rso}. They solve the problem of sampling preference data from the optimal latent model, without actually having access to that model.
Moreover, recent work by \citet{madhow2026chernoff} studies inference-time reward alignment with learned rejection statistics, with applications to diffusion models. For a given tilt, they trade sampling efficiency against approximation, producing approximate samples with total-variation guarantees. This extends rejection sampling to tilts for which global bounds are too loose, and is complementary to our work. Our focus is a calibration view, which includes both sampling and choosing the tilt. Selecting it by cross-entropy minimization calibrates the statistic without sacrificing log loss, avoiding the quality--calibration trade-off of temperature and truncation methods, and should result in smaller tilts for which sampling can be done at low cost.

\section{Preliminaries}\label{sec:pre}
\subsection{Setup and Notation} Following the setup of \citep{braverman2020calibration, val25}, we assume there exists a latent reference distribution $P$ over sequences of tokens. We split documents into a prompt $x$ and a response $y$, so that $(x,y)\in \V^{|x|+T}$, where $\V$ is the vocabulary and $T$ is the maximal response length. We let $Q$ denote an auto-regressive base model, meaning that $Q(y\mid x)=\prod_{i=1}^{T}Q(y_i\mid xy_{<i})$ where $xy_{<i}$ is the concatenation of $x$ and the prefix of length $i-1$ of $y$.
Thus $Q$ is a model of next-words, and given a partial response, which we call \emph{context} $c=(x,y')$ (where $|y'|<T$), we let $Q_c$ denote the next-token distribution over $\V$ given the context $c$ (i.e., $Q_c(w)=Q(w\mid c)$).

For $0\le i \le T$ and a model $R$ we let $c_i\sim R$ denote a random partial context $(x,y_{\le i})$ generated by sampling a random prompt $x\sim P$ and sampling a partial completion of length $i$ from $R$, $y_{\le i}\sim R(\cdot \mid x)$. We also define the distribution $D_R$ obtained by uniformly drawing $1\le i\le T$ and then drawing $c_{i-1}\sim R$.

The \emph{average entropy} of a model $R$ is defined by $H(R):=\frac{1}{T}\E_{c_T\sim R}[-\log R(y\mid x)]$ (full sequence probability), and the \emph{average entropy at position $1\le t\le T$} is defined by the next-token entropies $H_t(R)=\E_{c_t\sim R}[-\log Q(y_t\mid c_{t-1})]$. Since the models are auto-regressive, it holds $H(R)=\frac{1}{T}\sum_{t=1}^T H_t(R)$.
Similarly, the \emph{cross entropy} (CE) error against the reference $P$ is defined by $\cL(P,R):=\frac{1}{T}\E_{c_T\sim P}[-\log R(y\mid x)]$, and the \emph{CE at position $t$} by $\cL_t(P,R)=\E_{c_t\sim P}[-\log R(y_t\mid c_{t-1})]$. We also have $\cL(P,R)=\frac{1}{T}\sum_{t=1}^T\cL_t(P,R)$. At last, the \emph{KL-divergence} of two distributions $p,q$ is defined by $\KL{p}{q}=\E_{X\sim p}[\log(p(x)/q(x))]$.

\subsection{Calibration}
Let $f$ be some statistic, that is a real-valued function over sequences. As auto-regressive models predict the next word, the mean of $f$ for some context $c$ and model $R$ is $\E_{w\sim R_c}[f(c,w)]$. Averaging over contexts drawn from the reference distribution gives the following definition: \[\mu_R:=\E_{c\sim D_P}[\E_{w\sim R_c}[f(c,w)]]= \frac{1}{T}\sum_{t=0}^{T-1}\E_{c_t\sim P}[\E_{w\sim R_{c_t}}[f(c_t,w)]]. \] 
Given the base model $Q$ the goal is to find a model $R$ such that $\mu_R=\mu_P$ (moment matching).
\citet{braverman2020calibration} propose the following simple algorithm. Find $\alpha$ that minimizes $\ell(\alpha):=\cL(P,Q^{\alpha})$, where $Q^{\alpha}$ is the ET distribution given by \(Q^{\alpha}(w\mid c):=Q(w\mid c)\cdot e^{\alpha f(c,w)}/Z_c(\alpha)\) where $Z_c(\alpha)=\sum_{w\sim \V}Q(w\mid c)\cdot e^{\alpha f(c,w)}$. Denote the minimizer by $\alpha_*$, and denote $\mu_{\alpha} = \mu_{Q^{\alpha}}$. Then $\mu_{\alpha_*}=\mu_P$, following from the fact $\ell(\alpha)$ is convex, with $\ell'(\alpha)=\mu_{\alpha}-\mu_P$ and $\ell^{\prime\prime}(\alpha)=\E_{c\sim D_P}\Var_{w\sim Q_c^{\alpha}}[f(c,w)]$.

In \autoref{app:reward-interpretation}, we elaborate on an interpretation of this CE-minimization algorithm as a reward maximization problem in a KL-trust-region around the base model $Q$.

\begin{remark}\label{rem:local-moment}
    The moment defined above, $\mu_R$, is a \textbf{next-token} moment (also called \textbf{teacher-forced}), in the sense that contexts are taken from $P$, and only the last word $w$ is taken from $R$. That is, we treat the model as a next-token model, and not as a model over sequences. This is not the same as \textbf{full-sequence} moment matching, where we take \textbf{prompts} from $P$ and the expectation is taken over \textbf{full responses} from $R$ (sequences of length $T$, instead of a single token). \citet{val25} define entropy calibration as the matching of $H(R)=\cL(P,R)$, which is equivalent to full-sequence entropy moment matching. In particular, next-token moment matching is weaker than full-sequence moment matching, and we must adjust our expectations when testing for miscalibration. \citet{braverman2020calibration} show that ET over sequences of length $T$ gives a full-sequence calibrated model, but requires computing a partition function over all sequences, which is completely infeasible.
\end{remark}

\section{Rejection Sampling Calibration}
\label{sec:exact-rejection}
Fix a context $c$ and parameter $\alpha$, and suppose a bound $B$ is cheaply available, satisfying $$\alpha \cdot f(c,w)\le B$$
for every $w$ where $Q_c(w)>0$. Consider the following sampling procedure:

\begin{algorithm}[H]
    \caption{Exact Rejection Sampling}
    \label{alg:rejection-sampling}
    \begin{algorithmic}[1]
        \Require{Sampling access to $Q_c$, $\alpha\in \R$ and a global bound $B\ge \max_w \alpha\cdot f(c,w)$.}
        \Ensure{A sample $w\sim Q_c^a$.}
        \While{a word was not yet accepted}
            \State{Sample $w\sim Q_c$ and accept with probability $\frac{\exp(\alpha \cdot f(c,w))}{\exp(B)}$.} \Comment{Requires an evaluation of $f$}
        \EndWhile
    \end{algorithmic}
\end{algorithm}

\begin{lemma}\label{lem:rejection}
For a fixed context $c$, parameter $\alpha$ and a bound $B$ satisfying $\max_w \alpha\cdot f(c,w)\le B$, the sampling procedure above is identical to sampling from $Q_c^{\alpha}$ (the tilted distribution). Letting $N_\alpha(c)$ denote the number of rounds until acceptance, it is a geometric random variable with mean $\frac{e^{B}}{Z_c(\alpha)}$.
\end{lemma}

The proof is in \autoref{app:proofs}. The lemma shows the partition function affects runtime although it isn't explicitly computed. With the optimal bound $B_c:=\max_{w}\alpha \cdot f(c,w)$, the mean is
\[  
    \E [N_\alpha (c)]=\frac{e^{B_c}}{Z_c(\alpha)}=\max_{w}\frac{Q_c(w)e^{\alpha f(c,w)}}{Q_c(w) \cdot Z_c(\alpha)}
  =\left\|\frac{Q_{c}^\alpha}{Q_c}\right\|_\infty.
\]
A loose available bound $B\ge B_c$ multiplies this cost by $e^{B-B_c}$. We start with two trivial bounds:

\begin{lemma}\label{lem:jensen}
    Suppose $\alpha\le 0$ and the statistic is non-negative $f\ge 0$. Then:
\begin{enumerate}
    \item (Jensen Bound) Taking $B=0$, we have $\E[N_\alpha(c)]\le \exp(|\alpha|\cdot \E_{w\sim Q_c}[f(c,w)])$.
    \item Using any valid envelope $B$, for any $t>0$, we have $\E[N_\alpha(c)]\le \frac{e^t}{\Pr_{w\sim Q_c}[\alpha\cdot f(c,w)\ge B-t]}$.
\end{enumerate}
\end{lemma}

The proof is in \autoref{app:proofs}. We can further bound the number of expected samples using properties of $f$'s distribution over the base and tilted model:

\begin{lemma}\label{lem:variation}
Let $\alpha\ne0$ and $B_c$ denote the optimal rejection bound. Then
\[
\log \|Q_c^\alpha / Q_c\|_{\infty} =B_c-\alpha\E_{Q_c}[f(c,w)]-\KL{Q_c}{Q_c^\alpha} =B_c-\alpha \E_{Q_c^\alpha}[f(c,w)]+\KL{Q_c^\alpha}{Q_c}.
\]
\end{lemma}

The proof is in \autoref{app:proofs}. \autoref{lem:jensen} and \autoref{lem:variation} give complementary explanations for a small proposal count. On the one hand, if the mean $\E_{w\sim Q_c}[f(c,w)]$ is small, \autoref{lem:jensen} guarantees a small proposal count. On the other hand, if the mean is large but close to the upper bound (concentrated around the bound), \autoref{lem:variation} guarantees a small proposal count. It is important to note that both bounds are multiplicative in $|\alpha|$, so `small' has relative meaning, as the scale of $\alpha$ and $f$ can compensate for each other.

We next relate the tilt magnitude to the residual calibration loss. Recall that $\ell''(u)=\E_{c\sim D_P}\Var_{Q_c^u}[f(c,w)]$ is the average conditional variance.

\begin{lemma}
\label{lem:curvature}
Let $\alpha$ lie between $0$ and $\alpha_*$, and set $\eps=\ell(\alpha)-\ell(\alpha_*)$. If $0<\ell''(u)\le V_{\max}$ between $\alpha$ and $\alpha_*$, then
\[
\eps\le\frac{V_{\max}}{2}|\alpha-\alpha_*|^2,\qquad
|\alpha|\le |\alpha_*|-\sqrt{2\eps/V_{\max}}.
\]
Therefore, $|\ell'(\alpha)|\le\sqrt{2V_{\max}\eps}$.
\end{lemma}

The proof is in \autoref{app:proofs}. The main take-away from the lemma is that the residual log-loss $\eps=\ell(\alpha)-\ell(\alpha_*)\le\ell(0)-\ell(\alpha_*)$ controls the magnitude of a possible solution $\alpha$ that is $\eps$-sub-optimal (in log-loss). If the reference distribution matches (at least partially) the distribution that the base model $Q$ was trained on, we expect little room for CE error improvement. Thus, for a well behaved statistic (with small average variance), the lemma quantifies how stopping $\eps$-short may give a tilt $\alpha$ which is possibly much smaller in magnitude than $\alpha_*$, leading to smaller proposal counts in the rejection sampling approach.

For the special case of non-negative $f\ge 0$ and $\alpha_*<0$, we combine the previous results into the following theorem.
\begin{theorem}
\label{thm:minimal-calibration}
Suppose $f\ge0$, $\alpha_*<0$, and $0<\ell''(u)\le V_{\max}$ on $[\alpha_*,0]$. Fix $\alpha\in [\alpha_*,0]$ and write $\eps=\ell(\alpha)-\ell(\alpha_*)$. Rejection sampling with $B=0$ samples exactly from $Q_c^\alpha$, with
\[
\E[N_\alpha(c)]
\le \exp \left(\E_{Q_c}[f(c,w)]
\left(|\alpha_*|-\sqrt{2\eps/V_{\max}}\right)\right).
\]
\end{theorem}

\begin{proof}
Combine \autoref{lem:curvature} with the Jensen bound in \autoref{lem:jensen}.
\end{proof}

We also point out that in the other direction, if $\ell''\ge V_{\min}>0$ on $[\alpha_*,0]$, then Taylor's theorem around $\alpha_*$, where $\ell'(\alpha_*)=0$, gives $\ell(0)-\ell(\alpha_*)\ge\frac{V_{\min}}{2}\alpha_*^2$, that is,
\[
|\alpha_*|\le\sqrt{2\big(\ell(0)-\ell(\alpha_*)\big)/V_{\min}}.
\]
Hence a model whose cross-entropy can improve only slightly needs only a small tilt and, by \autoref{lem:jensen}, pays little for it.

\paragraph{Choosing a Small Tilt in Practice.}
A simple way to favor small magnitudes is to start at zero and stop when the derivative is sufficiently small. A simple bisection approach leads to the smallest-magnitude $\alpha$ with derivative that is sufficiently small.
Since $\ell'(\alpha)=\mu_\alpha-\mu_P$, the stopping criterion directly controls moment-calibration error. A small available CE improvement and bounded variance can put the starting point (zero) close to the stopping threshold, without requiring optimization all the way to $\alpha_*$.
For $f\ge0$ and $B=0$, the expected proposal count increases as the negative tilt has larger magnitude, so the smallest-magnitude feasible tilt is also the cheapest.

\subsection{Application to Entropy Calibration}
Language models commonly exhibit an upward entropy bias: the next-token entropy on model-generated text is higher than that of true text \citep{braverman2020calibration,val25}. For the statistic $f(c,w)=H(Q_{cw})$, we consider the miscalibrated regime $\mu_0>\mu_P$ on reference contexts. Under this assumption, $\ell'(0)>0$ and the CE-minimizing tilt is negative. Since entropy is nonnegative, every $\alpha\le0$ satisfies $\alpha\cdot H(Q_{cw})\le0$, so $B=0$ is a valid rejection bound, available without any additional computation.

\subsection{Clipping and Approximate Rejection Sampling}
As we've shown above, exact rejection sampling costs the maximal ratio $Q_c^a(w)/Q_c(w)$ on average, potentially making the approach too expensive. A possible solution in this case is clipping the upper tail of the distribution. For a fixed context $c$ and cutoff $\tau>1$, let $R_\tau$ be obtained by clipping $Q_c^\alpha(w)$ at $\tau Q_c(w)$ and renormalizing. In \autoref{app:proofs} we prove \autoref{lem:clipped-mass}, which is based on a tail bound of \citet{braverman2017interactive}, and gives us
\[
\TV(R_\tau,Q_c^\alpha)\le\min\left\{1,\frac{\KL{Q_c^\alpha}{Q_c}+\log 2}{\log\tau}\right\}.
\]
Thus, when $\log(\tau)$ is large compared to the KL divergence, the cutoff affects only a small mass of the tilted distribution, hence reducing the proposal count substantially. However, the clipping procedure we discuss here cannot be efficiently implementable, as it requires evaluating the partition function. We leave this for future work.

\section{Experiments}
\label{sec:experiments}
\subsection{Goals and Setup}
We design an experiment very similar to the experiments in \citet{val25}. Our goal is two-fold: show that our approach \textbf{improves} miscalibration, and measure the sampling efficiency. We do not measure the performance overhead, but only the sample efficiency, as performance proportional to the sampling overhead requires a careful implementation, reminiscent of implementing speculative decoding \citep{spec-dec,spec-dec2}. Moreover, as discussed in \autoref{rem:local-moment}, we do not expect this approach to completely fix miscalibration, as we measure it in a full-sequence manner, like in \citet{val25}.

The basic flow of the experiments is: (1) Fit $\alpha$ that minimizes log-loss; (2) Evaluate the average \emph{base} model entropy for each generation step, averaged over text generated by the base model (\textit{base trajectories}); (3) Evaluate the average \emph{tilted} model entropy for each generation step, averaged over text generated by the tilted model (\textit{tilted trajectories}).

We perform the following experiments:
\begin{enumerate}
    \item We evaluate Qwen2.5 \citep{qwen2.5} models of size 1.5B, 3B and 7B, on the task of completing passages from the \wiki\;dataset \citep{wikitext}. This can be directly compared with results of \citet{val25}.
    \item We evaluate Qwen3 \citep{qwen3} models of sizes 1.7B, 4B and 8B, on the task of writing story completions from the \WP\;dataset \citep{writingprompts}.
    \item We evaluate SmolLM3-3B \citep{smol} on the task of completing passages from \wiki.
\end{enumerate}
We use base models (no instruction tuning), and default (usually \texttt{bfloat16}) accuracy. The inference library we use is HuggingFace \texttt{transformers} \cite{transformers} library, with a custom generator loop for the rejection sampling implementation. Our code is made available in a dedicated \href{https://github.com/yahelu/Efficient-Calibration-via-Rejection-Sampling}{\texttt{GitHub}} repository. In our tests we used a single Nvidia L40s GPU. We next elaborate on the implementation of each step.

\subsubsection{Calibration Step}
To fit $\alpha$ for a model, we compute the CE error empirically, making it into a log-loss \[
    \hat{\cL}(P,Q^\alpha)=-\frac{1}{N}\sum_{i=1}^N \log Q^\alpha (y^{(i)}\mid c^{(i)}),
    \]
where $(c^{(i)},y^{(i)})_{i=1}^N$ are sampled from the reference distribution ($c$ is a context and $y\in \V$ is the true next token). In our experiment, the reference distribution is taken from the \wiki\;or \WP\;datasets. We split documents into evaluation and calibration bins, and use the calibration bin to compute the log loss. In particular, we let the calibration subset consist of 200 documents and from each document we draw 50 contexts starting at random positions.

However, computing $\log Q^\alpha$ requires computing the partition function, which we wish to avoid. The derivative of $\hat{\cL}(P,Q^\alpha)$ with respect to $\alpha$ is $\frac{1}{N}\sum_i [\E_{w\sim Q^\alpha(\cdot \mid c^{(i)})}[H(Q_{c^{(i)}w})]- H(Q_{c^{(i)}y^{(i)}})]$. We estimate the expectation term by sampling $R$ tokens $w_{i,1}\ldots,w_{i,R}$ from $Q^\alpha(\cdot \mid c^{(i)})$ for each $i\in [N]$, implemented via rejection sampling. This gives us an estimate for $\hat{\cL}^{\prime}$: 
\[
    \tilde{\cL}^{\prime}(P,Q^\alpha)=\frac{1}{NR}\sum_{i=1}^N \sum_{r=1}^R H(Q_{c^{(i)}w_{i,r}})-\frac{1}{N}\sum_{i=1}^N H(Q_{c^{(i)}y^{(i)}}).
\] 
We then use the bisection approach discussed previously to optimize $\alpha$. This is written formally in \autoref{alg:fit-alpha}, found in \autoref{app:fit-alpha}.

\subsubsection{Evaluation Step}
We evaluate each model in its tilted and non-tilted version, by generating completions of up to 1000 tokens. For each document of the evaluation subset, we prompt the model with the first 128 tokens and continue decoding until the special EOS token is reached. The evaluation subset is comprised of 1000 randomly chosen documents. At each step, we record the entropy of next token distribution. In tilted models, we use the rejection sampling approach with $B=0$, and record the number of tokens drawn until acceptance.

For each evaluated model $R\in\{Q,Q^\alpha\}$, we plot its next-token entropy on contexts generated by $R$, together with the average number of proposals per accepted token (for the tilted model), taking averages separately at each generation step. In the fixed-horizon notation of the preliminaries, the corresponding population entropy is
\(H_t(R)=\E_{c_{t-1}\sim R}[H(R_{c_{t-1}})]\).

\begin{remark}
Exactly computing the next-token entropy of the tilted model $H(Q^\alpha_c)$ is too computationally expensive, since it requires evaluating $f(c,\cdot)$ on the entire vocabulary. The base entropy $H(Q_c)$, however, is available from the logits, so we estimate only the correction $H(Q_c)-H(Q^\alpha_c)$. Writing $\beta=-\alpha\ge 0$ and $s_c=-\log Q_c$, this correction is an integral of covariances along the tilt path,
\[
H(Q_c)-H(Q^\alpha_c)=\int_0^{\beta}\operatorname{Cov}_{Q^{-b}_c}\!\big(s_c+b\,f(c,\cdot),\,f(c,\cdot)\big)\,\rd b
\]
(\autoref{cor:int-difference}). Drawing $\gamma\sim\mathrm{Unif}[0,\beta]$ and two independent samples from $Q^{-\gamma}_c$ by rejection sampling gives an unbiased estimator of this integral (\autoref{lem:unbiased-cov-estimator}), whose second moment is $O(\beta^2)$ when $\operatorname{Var}_{Q_c}(s_c)$ is bounded uniformly over contexts (\autoref{lem:uniform-bound-cov}). Hence the Monte Carlo error vanishes with the tilt. Details are in \autoref{app:entropy}.
\end{remark}

\paragraph{Held-Out Predictive Quality.}

In the plots, we include the log-loss of the base model $Q$ over the evaluation documents, which is the baseline showing the miscalibration gap in the base model.

We also evaluate the calibrated model's $Q^\alpha$ log-loss. For this we need to approximate the partition function, which we do by sampling $R=64$ i.i.d. draws $w_1,\ldots,w_R\sim Q_c$ for each context $c$ and report $\hat{Z}_c(\alpha)=\frac{1}{R}\sum_r e^{\alpha f(c,w_r)}$ (this has $O(1/R)$ bias). We choose contexts by randomly choosing documents of different lengths out of the evaluation set.

Furthermore, we report the multiclass Brier score, which again requires the partition function. Hence we use the same approximation method used in the calibration step. We report the 95\% bootstrap interval of the paired difference between $Q^{\alpha}$ and $Q$ over documents.

\subsection{Results}
\begin{figure}[t]
    \centering
    \includegraphics[width=1\linewidth]{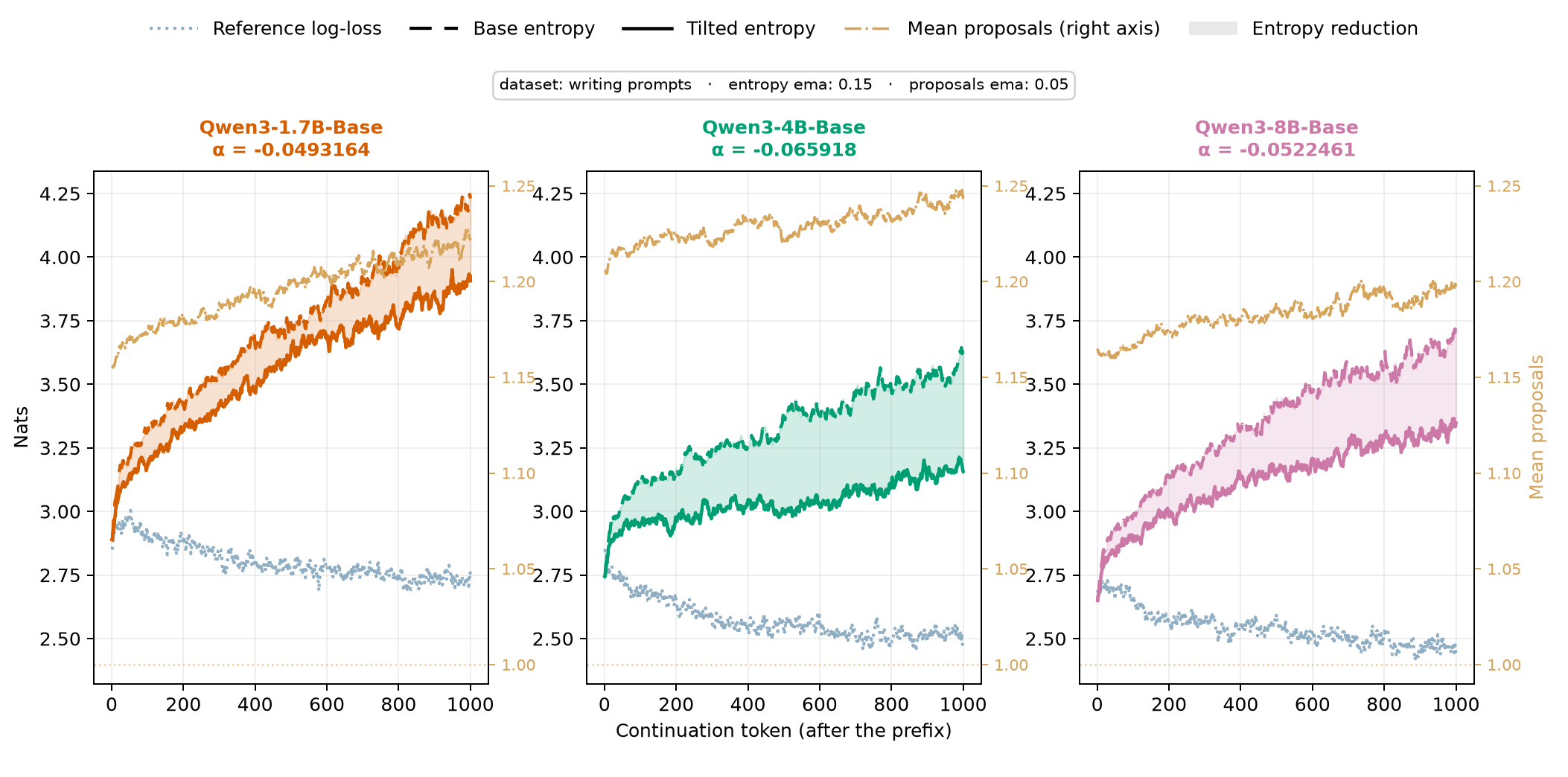}
    \caption{Results for Qwen3 models.}
    \label{fig:qwen3}
\end{figure}
\begin{figure}[t]
    \centering
    \includegraphics[width=1\linewidth]{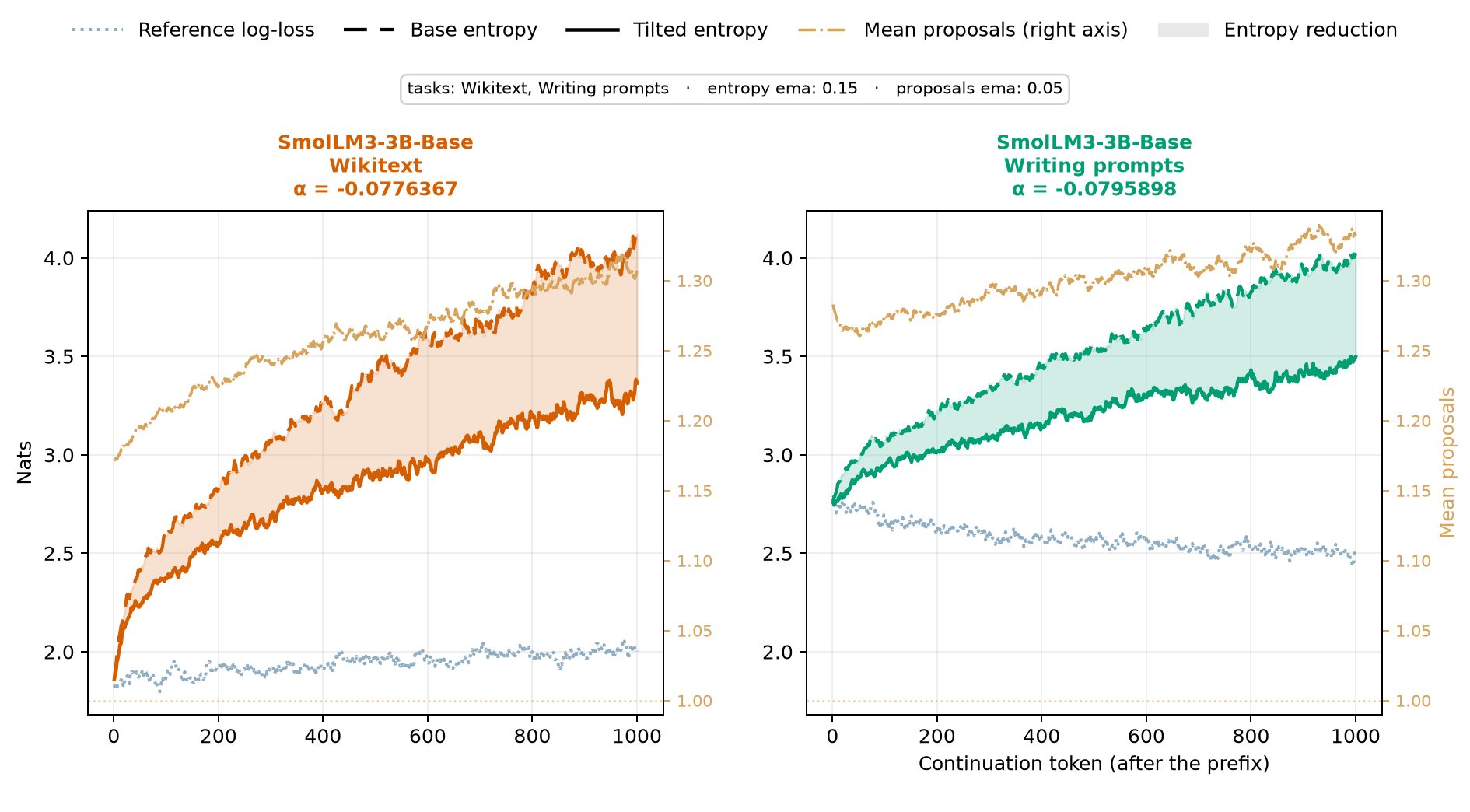}
    \caption{Results for SmolLM3-3B on two different tasks.}
    \label{fig:smol}
\end{figure}

\begin{table}[t]
\centering
\caption{Held-out predictive quality of the base model $Q$ and the calibrated model $Q^{\alpha}$ on the same sampled evaluation positions. NLL in nats per token, multiclass Brier score in $[0,2]$. $\Delta$ is calibrated minus base. Bracketed Brier values are 95\% bootstrap intervals over documents. Lower is better for both scores. Q stands for Qwen, Smol for SmolLM3, Wiki for \wiki\;and WP for \WP.}
\label{table:1}
\small
\begin{tabular}{llr rrr rrr}
\toprule
 & & & \multicolumn{3}{c}{NLL} & \multicolumn{3}{c}{Brier} \\
\cmidrule(lr){4-6}\cmidrule(lr){7-9}
Model & Data & $\alpha$
& $Q$ & $Q^{\alpha}$ & $\Delta$ ($\times10^{-3}$)
& $Q$ & $Q^{\alpha}$ & $\Delta$ ($\times10^{-3}$) \\
\midrule
Q2.5-1.5B & Wiki & $-0.084$
& 2.1296 & 2.1257 & $-3.9368$
& 0.5930 & 0.5932 & $+0.2535\;[-0.45, +0.97]$ \\
Q2.5-3B & Wiki & $-0.063$
& 1.9722 & 1.9695 & $-2.7439$
& 0.5626 & 0.5626 & $+0.0744\;[-0.54, +0.69]$ \\
Q2.5-7B & Wiki & $-0.049$
& 1.8750 & 1.8729 & $-2.0880$
& 0.5523 & 0.5517 & $-0.6397\;[-1.18, -0.05]$ \\
Smol-3B & Wiki & $-0.078$
& 1.9211 & 1.9171 & $-3.9526$
& 0.5622 & 0.5622 & $+0.0182\;[-0.69, +0.68]$ \\
\midrule
Q3-1.7B & WP & $-0.049$
& 2.8513 & 2.8490 & $-2.2519$
& 0.7246 & 0.7247 & $+0.0915\;[-0.44, +0.65]$ \\
Q3-4B & WP & $-0.066$
& 2.6188 & 2.6159 & $-2.8882$
& 0.6967 & 0.6971 & $+0.4535\;[-0.17, +1.12]$ \\
Q3-8B & WP & $-0.052$
& 2.5264 & 2.5249 & $-1.4949$
& 0.6879 & 0.6881 & $+0.1087\;[-0.48, +0.69]$ \\
Smol-3B & WP & $-0.080$
& 2.6145 & 2.6132 & $-1.2985$
& 0.7003 & 0.7008 & $+0.5031\;[-0.20, +1.20]$ \\
\bottomrule
\end{tabular}
\end{table}

We describe our results in figures \ref{fig:qwen2.5}, \ref{fig:qwen3} and \ref{fig:smol}. The predictive quality metrics are reported in \autoref{table:1}. Based on the plots and the table, we observe the following:
\begin{itemize}
    \item The average entropy drops in all the tasks and models, but it's still not at the level of the reference log-loss. This shows that \textit{next-token} entropy calibration transfers partially to \textit{full-sequence} entropy calibration, but with varying efficiency. Some models exhibit more transfer than others.
    \item Tilting beyond $\alpha$ closes more of the gap between generation entropy and log-loss, at the cost of deteriorating log-loss and higher proposal rates. This is shown in \autoref{app:sweep}.
    \item The rejection sampling is efficient, and becomes more efficient when the entropy levels are lower. In particular, the more capable models (larger models) exhibit better rejection efficiency, in line with the theory. We point out that for Qwen3-4B on \WP, the log-loss reduction of the tilted model is larger than that of Qwen3-1.7B (-2.88e-3 nats compared with -2.25e-3 nats), which is accompanied by a larger tilt, hence more rejections. This directly supports our theory, that models with less improvement room will see fewer rejections, although it is surprising that the 4B model has more room for improvement compared with 1.7B on this task.
    \item The SmolLM3-3B model tends to exhibit much higher entropy compared with other models (reaching 3.5 nats quickly). Correspondingly, we see that the performance of rejection sampling is worse (25-35\% overhead).
    \item The quality of the tilted models is almost identical compared to the base models. In particular, log-loss (NLL) is a bit lower and Brier scores are almost identical. The differences are not large but consistent. This points to the tilted models not losing quality, as measured by log-loss and Brier scores.
    
\end{itemize}

Furthermore, in our tests we exhibited that base-entropy and the estimated tilted entropy are very close in practice. This is expected of course, as we elaborate in \autoref{app:entropy}. We also exhibited complete entropy collapse in instruction and post-trained model versions, similar to the phenomena described by \citet{val25}. Inspecting the generated responses of these models suggests that the entropy collapse is due to the models refusing to complete text, falling back to internal reasoning, asking questions, answering their own generated questions, and repeated mentioning of the user's requests (although no such requests were made).

\section{Discussion}\label{sec:discussion}

Following the theoretical and experimental results, we wish to highlight three broader implications of our approach.

First, our results show that \textit{next-token calibration} (see \autoref{rem:local-moment}) partially transfers to full-sequence calibration, at least in the case of entropy calibration. In our experiments, full-sequence calibration would be interpreted as the average entropy staying close to the log-loss, as discussed in \citet{val25}. Establishing conditions under which such transfer happens, remains an important question for future study. It is particularly interesting following our work, as next-token calibration becomes practical using our approach. \autoref{app:sweep} suggests that the tilt fitted for next-token calibration under-corrects full-sequence calibration: increasing it closes considerably more of the gap at the cost of next-token miscalibration (the tilt overshoots the next-token moment), rising rejection rates and possibly higher log-loss compared with the base model.

Second, the main limitation of our approach is that it might fail to be efficient when a very large tilt is required, or when the statistic has an unfavorable distribution. Coming up with approximate methods, for example some practical implementation of the clipping method (see \autoref{lem:clipped-mass}), may open up the possibility to overcome unfavorable distributions.

Third, we re-iterate that calibration greatly depends on the reference distribution which describes some latent task. Calibration cannot endow the model with new capabilities, or correct problems in the model's understanding, but it can help the model to hone internal capabilities. Moreover, the fact it is targeted and dynamic implies it can be applied dynamically on the fly. Future work into simultaneous calibration of multiple statistics is a direction we find very interesting, as it allows composing preferences based on the task at hand. Furthermore, instruction tuned models may not suffer from entropy miscalibration (as shown by \citet{val25} and exhibited in our tests too) due to loss of diversity, but that does not rule out other tasks on which tuned models suffer miscalibration. It would be interesting to identify such tasks in order to fix their miscalibration.

\section*{AI Statement}
We have used OpenAI Codex extensively in our coding efforts. Mathematical proofs were partially proposed by OpenAI ChatGPT, which was also used very lightly for searching related work. The draft was not written by AI, aside from minor edits and formatting. All claims, code and references were validated by the authors, who take full responsibility.

\section*{Acknowledgments}
O.W. is supported by ISF grant \#3011005535 and ERC Starting Grant (CODY 101039914). Y.U. is supported by ERC Starting Grant (CODY 101039914). 

\bibliography{main}
\bibliographystyle{iclr/iclr2027_conference}
\newpage
\appendix
\section{Extended Related Work}\label{app:related-work}
\paragraph{Exponential Tilting in RL literature}
The KL-trust-region RL problem \citep{peters2010reps, khalifa, dm,rl-with-kl} is defined as: \[
    R^*=\argmax_R \E_{R}[f]\quad\text{subject to}\quad \KL{R}{Q}\le \eps \]

Here $Q$ is the base model, $f$ is the reward function, and $\E_R$ is the expectations over generations sampled from a model $R$. The optimal solution is an ET. The usual approaches that give feasible solutions tend to avoid ET.

The usual solution directly optimizes over the model's parameter space (fine-tuning), which recovers an approximation of the exponential tilt, as not every tilt can be implemented in the model's parameter space. Moreover, this technique does not provide any control over the CE-loss, potentially leading to mode collapse \citep{mode-collapse}. The upside of this approach is that it side-steps the need to compute the partition function and reward function at \textbf{inference} time. However, full fine-tuning is potentially very expensive and limited to pre-defined reward functions, lacking the ability to support many reward functions or a dynamic context-dependent application of those adjustments.

Another training-time solution worth mentioning is the direct preference optimization algorithm (DPO) \citep{DPO}, that allows fine-tuning a model without ever computing the reward function $f$ explicitly, and relies on the function satisfying the \citet{brad-terry} model. In this case, the Bradley-Terry model allows computing the tilted distribution without ever computing the partition function.

Test-time approaches to RL like \citet{genarm, DEAL, args} attempt to allow direct access to an ET model, based on the reward function $f$. \citet{genarm} make the problem of computing the partition function easy by making $f$ auto-regressive, so $f(w)$ is obtained for all $w\in \V$ at the cost of one. However, as shown by \citet{braverman2020calibration}, the one-step look-ahead is essential in some cases, and many interesting reward functions do not admit a clean auto-regressive formulation. Other works, like \citet{args} and \citet{DEAL}, use sampling and search techniques that go way into the future, in order to approximate the distribution, leading to inaccuracies or large implementation overheads.

\section{Proofs}\label{app:proofs}

\begin{proof}[Proof of \autoref{lem:rejection}]
Let $W\sim Q_c$ be the random token we sample, then it is accepted (independently) with probability $e^{\alpha f(c,W)-B}$. Thus for fixed $w\in \V$, we have $\Pr_{W}[W=w,\text{accepted}]=Q_c(w)e^{\alpha f(c,w)-B}$. Summing over $w\in \V$ shows that the probability of acceptance is $e^{-B}Z_c(\alpha)$. Therefore,
\[
\Pr_{W}[W=w\mid \text{accepted}] = \frac{\Pr_{W}[W=w,\text{accepted}]}{\Pr_W[\text{accepted}]}=Q_c(w)e^{\alpha f(c,w)-B}\frac{e^B}{Z_c(\alpha)}=Q_c^{\alpha}(w).
\]
\end{proof}

\begin{proof}[Proof of \autoref{lem:jensen}]
    By Jensen's inequality, $Z_c(\alpha)=\E_{Q_c}[\exp(\alpha f(c,w))]\ge \exp(\alpha\E_{Q_c}[f(c,w)])$. Taking the inverse and using $\alpha \le0$ gives the first item.
    For the second item, note that \[
        \E_{w\sim Q_c}[e^{\alpha f(c,w)}]\ge \E_{w\sim Q_c}[e^{\alpha f(c,w)}\cdot 1_{\{\alpha f(c,w)\ge B-t\}}]\ge e^{B-t}\Pr_{w\sim Q_c}[\alpha f(c,w)\ge B-t].\]
    Thus, $e^B/Z_c(\alpha)\le e^t / \Pr_{w\sim Q_c}[\alpha f(c,w)\ge B-t]$.
\end{proof}

\begin{proof}[Proof of \autoref{lem:variation}]
By the definition of $B_c$, we have $\log \|Q_c^{\alpha}/Q_c\|_{\infty}=B_c-\log Z_c(\alpha)$. Expanding the tilt in each KL gives
\[
\KL{Q_c}{Q_c^\alpha}=\log Z_c(\alpha)-\alpha \E_{Q_c}[f(c,w)],\quad 
\KL{Q_c^\alpha}{Q_c}=\alpha\E_{Q_c^\alpha}[f(c,w)]-\log Z_c(\alpha).
\]
Substitution gives both identities.
\end{proof}

\begin{proof}[Proof of \autoref{lem:curvature}]
Taylor's theorem and $\ell'(\alpha_*)=0$ give
\[
\eps=\ell(\alpha)-\ell(\alpha_*)=\int_{|\alpha|}^{|\alpha_*|}(u-|\alpha|)\ell''(\sign(\alpha_*)u)\,\rd u.
\]
Bounding the integrand proves the distance inequalities. Moreover,
$|\ell'(\alpha)|\le V_{\max}|\alpha-\alpha_*|$, so $\alpha-\ell'(\alpha)/V_{\max}$ lies on the same segment. Taylor's upper bound at this point gives
\[
\ell(\alpha_*)\le\ell\bigl(\alpha-\ell'(\alpha)/V_{\max}\bigr)
\le\ell(\alpha)-\frac{|\ell'(\alpha)|^2}{2V_{\max}},
\]
which proves the gradient bound.
\end{proof}

\begin{lemma}[Clipping error]
\label{lem:clipped-mass}
Fix a context $c$ and a tilt parameter $\alpha$, and write $K_c:=\KL{Q_c^\alpha}{Q_c}$. For a cutoff $\tau>1$, define the removed mass and the normalized clipped distribution by
\[
m_\tau:=\sum_{w\in\V}\max\{Q_c^\alpha(w)-\tau Q_c(w),0\}, \quad R_\tau(w):=\frac{\min\{Q_c^\alpha(w),\tau Q_c(w)\}}{1-m_\tau}.
\]
Then $0\le m_\tau<1$, and
\[
\TV(R_\tau,Q_c^\alpha)\le m_\tau
\le\Pr_{w\sim Q_c^\alpha}\!\left[\frac{Q_c^\alpha(w)}{Q_c(w)}>\tau\right]
\le\min\left\{1,\frac{K_c+\log 2}{\log\tau}\right\}.
\]
In particular, for any $0<\delta<1$, choosing $\tau=\exp((K_c+\log 2)/\delta)$ ensures $\TV(R_\tau,Q_c^\alpha)\le\delta$.
\end{lemma}

\begin{proof}
The clipped measure has total mass $1-m_\tau$. Since an exponential tilt preserves the support of $Q_c$, this mass is positive, so $R_\tau$ is a probability distribution. If $m_\tau=0$, then $R_\tau=Q_c^\alpha$. Otherwise, define
\[
S_\tau(w):=\frac{\max\{Q_c^\alpha(w)-\tau Q_c(w),0\}}{m_\tau}.
\]
This is a probability distribution, and $Q_c^\alpha=(1-m_\tau)R_\tau+m_\tau S_\tau$. Thus
\[
\TV(R_\tau,Q_c^\alpha)=m_\tau\TV(R_\tau,S_\tau)\le m_\tau.
\]
Only tokens satisfying $Q_c^\alpha(w)>\tau Q_c(w)$ contribute to $m_\tau$, and their removed mass is at most their target probability. Hence
\[
m_\tau\le\Pr_{w\sim Q_c^\alpha}\!\left[\frac{Q_c^\alpha(w)}{Q_c(w)}>\tau\right].
\]

By \citet[Claim~5.1]{braverman2017interactive}, expressed in natural logarithms, for every $0<\delta<1$,
\[
\Pr_{w\sim Q_c^\alpha}\!\left[\frac{Q_c^\alpha(w)}{Q_c(w)}>\exp\!\left(\frac{K_c+\log 2}{\delta}\right)\right]<\delta.
\]
Indeed, the cited claim uses base-two divergence $I=K_c/\log 2$ and threshold $2^{(I+1)/\delta}$, which equals the exponential threshold above. If $(K_c+\log 2)/\log\tau<1$, apply the claim with $\delta=(K_c+\log 2)/\log\tau$. Otherwise, use the trivial probability bound of one. Combining these bounds proves the result and its stated choice of cutoff.
\end{proof}

\section{Estimating the Mean Tilted Entropy}
\label{app:entropy}

At generation step $t$, let $c_1,\ldots,c_N$ be the contexts generated by
the tilted model that are still active.  We wish to estimate
\begin{equation}
\label{eq:mean-tilted-entropy}
\bar H_N(\alpha):=\frac1N\sum_{i=1}^N H(Q_{c_i}^\alpha).
\end{equation}
Computing any one of these entropies exactly requires evaluating the tilt on
the entire vocabulary.  In contrast, the base entropies $H(Q_{c_i})$ are
available from the logits already computed during generation.  We therefore
compute their mean exactly and estimate only the correction
$H(Q_{c_i})-H(Q_{c_i}^\alpha)$.

Write $\beta=-\alpha\ge0$, $L=\log|\V|$, $s_c(w)=-\log Q_c(w)$, and
$f(c,w)=H(Q_{cw})\in[0,L]$. 

\subsection{Entropy Correction Formula}
We start with the following simple lemma:
\begin{lemma}
\label{lem:tilted-entropy-derivative}
For every context $c$ and $\gamma\in [0,\beta]$, we have
\[
\frac{\rd}{\rd \gamma}H(Q_c^{-\gamma})
=-\Cov_{Q_c^{-\gamma}}\bigl(s_c+\gamma\cdot  f(c,\cdot),f(c,\cdot)\bigr).
\]
\end{lemma}

\begin{proof}
Differentiating the log partition function gives
\[
\frac{\rd}{\rd \gamma}\log Z_c(-\gamma)
=\frac{\frac{\rd}{\rd\gamma}Z_c(-\gamma)}{Z_c(-\gamma)}=\frac{\sum_{w\in \V}Q_c(w)\cdot e^{-\gamma f(c,w)}\cdot (-f(c,w))}{Z_c(-\gamma)}=-\E_{Q_c^{-\gamma}}[f(c,\cdot)].
\]
Hence $\frac{\rd}{\rd \gamma}Z_c(-\gamma)=-Z_c(-\gamma)\cdot \E_{Q_c^{-\gamma}}[f(c,\cdot)]$, and for every function $g:\V\to\R$,
\begin{align*}
\frac{\rd}{\rd \gamma}\E_{Q_c^{-\gamma}}[g]&=\sum_{w}\frac{\rd}{\rd \gamma}\left(\frac{Q_c(w)\cdot \exp(-\gamma f(c,w))\cdot g(w)}{Z_c(-\gamma)} \right)
\\ &= \frac{1}{Z_c(-\gamma)^2}\sum_w Q_c(w)g(w)e^{-\gamma f(c,w)}\cdot \left(-Z_c(-\gamma) f(c,w) - \frac{\rd}{\rd \gamma} Z_c(-\gamma) \right) + \E_{Q_c^{-\gamma}}\left[\frac{\rd}{\rd \gamma}g\right]
\\ &= -\E_{Q_c^{-\gamma}}[g\cdot f(c,\cdot)]+\E_{Q_c^{-\gamma}}[g]\cdot \E_{Q_c^{-\gamma}}[f(c,\cdot)]+ \E_{Q_c^{-\gamma}}\left[\frac{\rd}{\rd \gamma}g\right]
\\ &=-\Cov_{Q_c^{-\gamma}}(g,f(c,\cdot )) + \E_{Q_c^{-\gamma}}\left[\frac{\rd}{\rd \gamma}g\right].
\end{align*}
Finally, the proof is finished by noting that
\[
H(Q_c^{-\gamma})=\E_{Q_c^{-\gamma}}\left[-\log \left(\frac{Q_c(w)e^{-\gamma f(c,w)}}{Z_c(-\gamma)}\right)\right] = \E_{Q_c^{-\gamma }}[s_c+\gamma \cdot f(c,w)]+\log Z_c(-\gamma),
\]
implying that (setting $g=s_c+\gamma f(c,\cdot)$, so $\frac{\rd}{\rd\gamma}g=f(c,\cdot)$):
\begin{align*}
    \frac{\rd}{\rd \gamma}H(Q_c^{-\gamma})=-\Cov(s_c+\gamma f(c,\cdot), f(c,\cdot))+\E_{Q_c^{-\gamma}}[f(c,\cdot)]-\E_{Q_c^{-\gamma}}\left[f(c,\cdot)\right]=-\Cov(s_c+\gamma f(c,\cdot),f(c,\cdot)).
\end{align*}
\end{proof}

\begin{corollary}\label{cor:int-difference}
It holds
\begin{equation}
\label{eq:entropy-path-identity}
H(Q_c)-H(Q_c^a)=\int_0^\beta
\Cov_{Q_c^{-b}}\bigl(s_c+b f(c,\cdot),f(c,\cdot)\bigr)\,\rd b.
\end{equation}
\end{corollary}
\begin{proof}
Integrate over $[0,\beta]$.
\end{proof}

\subsection{Estimating the Covariance Integral}
The covariance in \autoref{eq:entropy-path-identity} has a simple unbiased
estimator:

\begin{enumerate}
    \item Draw $\gamma\sim\Unif[0,\beta]$.
    \item Conditional on $\gamma$, draw $W_1,W_2\sim Q_c^{-\gamma}$ independently by rejection sampling. 
    \item Compute $f_j=f(c,W_j)$ for $j=1,2$, and define \begin{equation}
\label{eq:paired-variable}
Y_c:=\frac12
\bigl[s_c(W_1)-s_c(W_2)+\gamma(f_1-f_2)\bigr](f_1-f_2).
\end{equation}
\end{enumerate}

\begin{lemma}\label{lem:unbiased-cov-estimator}
Given $\gamma$, $Y_c$ is an unbiased estimator:
\[
\E[Y_c\mid \gamma]
=\Cov_{Q_c^{-\gamma}}\bigl(s_c+\gamma f(c,\cdot),f(c,\cdot)\bigr).
\]
\end{lemma}

Therefore
\begin{equation}
\label{eq:entropy-paired-expectation}
H(Q_c^\alpha)=H(Q_c)-\beta\E[Y_c].
\end{equation}
This avoids both the partition function and a full-vocabulary evaluation of
$f$.  It also estimates only the change from the known base entropy.  In
particular, the Monte Carlo error vanishes with the tilt: 

\begin{lemma}\label{lem:uniform-bound-cov}
Let $V(c):=\Var_{Q_c}(s_c)$ (can be computed from the base model's logits), then
\begin{equation}
\label{eq:paired-second-moment-short}
\E[(\beta Y_c)^2]
\le \frac{\beta^2L^2}{2}
\left(e^{\beta L/2}\sqrt{V(c)}+\frac{\beta L}{2}\right)^2.
\end{equation}
\end{lemma}
\begin{proof}
Note $Q_c^{-\gamma}(w)/Q_c(w)\le e^{\gamma L}$ and
$\Var_{Q_c^{-\gamma}}(f(c,\cdot))\le L^2/4$. Thus using the triangle inequality for standard deviations, we obtain
\[
\Var_{Q_c^{-\gamma}}(s_c+\gamma f(c,\cdot))
\le\left(\sqrt{\Var_{Q_c^{-\gamma}}(s_c)} + \sqrt{\Var_{Q_c^{-\gamma}}(\gamma f(c,\cdot))} \right)^2 \le \left(e^{bL/2}\sqrt{V(c)}+\frac{bL}{2}\right)^2.
\]
Combining this with $|f_1-f_2|\le L$ and
$\E[(X_1-X_2)^2]=2\Var(X_1)$ for independent, identically distributed
$X_1,X_2$ proves \autoref{eq:paired-second-moment-short}.
\end{proof}
Assuming we have a uniform bound (over contexts) for $V(c)$, we see that the second moment of the estimator vanishes with $\beta$, at the rate of $O(\beta^2)$.

\subsection{Sub-sampling Contexts}

Evaluating the correction on every generated context is unnecessary because
the reported quantity is their mean.  Let $S\subseteq[N]$ be a uniformly
random subset of size $m$, sampled without replacement.  For every $i\in S$,
draw $R$ independent copies $Y_{i,1},\ldots,Y_{i,R}$ of
\autoref{eq:paired-variable}, and define
\begin{equation}
\label{eq:subsampled-entropy-estimator}
\widehat H_{m,R}(\alpha)
:=\bar H_N(0)-\frac{\beta}{mR}
\sum_{i\in S}\sum_{r=1}^R Y_{i,r},
\qquad
\bar H_N(0):=\frac1N\sum_{i=1}^N H(Q_{c_i}).
\end{equation}
The first quantity $\widehat{H}_{m,R}(\alpha)$ is our estimator based on $m$ contexts and $R$ samples for each context, while $\bar{H}_N(0)$ is the average base-model entropy.

\begin{proposition}
\label{prop:subsampled-entropy-estimator}
$\widehat H_{m,R}(\alpha)$ is an unbiased estimator for $\bar H_N(\alpha)$.  Moreover, set
\[
d_i:=H(Q_{c_i})-H(Q_{c_i}^\alpha),\qquad
\sigma^2:=\frac1{N-1}\sum_{i=1}^N(d_i-\bar d)^2,
\]
where $\bar d=\frac{1}{N}\sum_i d_i$, and let
$\tau_i^2:=\Var(\beta Y_{c_i})$.  Then
\begin{equation}
\label{eq:subsampled-entropy-variance}
\Var\left(\widehat H_{m,R}(\alpha)\right)
=\left(1-\frac mN\right)\frac{\sigma^2}{m}
+\frac{1}{mNR}\sum_{i=1}^N\tau_i^2.
\end{equation}
\end{proposition}

\begin{proof}
By \autoref{eq:entropy-paired-expectation},
$\E[\beta Y_{i,r}]=d_i$.  Uniform sampling without replacement therefore
makes the estimated mean correction unbiased for $\bar d$, proving the first
claim.  The law of total variance separates the randomness of $S$ from the
Monte Carlo randomness conditional on $S$.  The variance of the sample mean
of a finite population is $(1-m/N)\sigma^2/m$, while
\[
\E_S\!\left[\frac{1}{m^2R}\sum_{i\in S}\tau_i^2\right]
=\frac{1}{mNR}\sum_{i=1}^N\tau_i^2,
\]
which proves \autoref{eq:subsampled-entropy-variance}.
\end{proof}

The two terms in \autoref{eq:subsampled-entropy-variance} isolate the only
approximations: sub-sampling contexts and estimating $d_i$s.
Sub-sampling error decreases as $1/m$ and is small when the entropy correction is
similar across contexts. The estimation of $d_i$s decreases as $1/(mR)$ and, by
\autoref{eq:paired-second-moment-short}, is small when the tilting parameter is small. In our experiments, at each generation position we choose $m=128$ contexts 
from the $N=1000$ generated sequences and apply \autoref{eq:subsampled-entropy-estimator}. This reduces the expensive look-ahead evaluations by a factor of about $7.8$ while preserving an unbiased estimate of the mean tilted entropy.

\section{Reward Interpretation of Next-Token Calibration}
\label{app:reward-interpretation}

As we alluded to in the intro and preliminaries sections, next-token calibration can be seen as a contextual bandits problem, which maximizes the average reward in a given KL trust region, or alternatively minimizes the KL divergence under a reward constraint. Throughout this section we assume $f$ is a reward function, and consider the case where the base model $Q$ under-performs on $f$, compared with the latent reference distribution. In particular, we assume that the \textit{next-token} average (see \autoref{rem:local-moment}) is lower, i.e., $\mu_P>\mu_Q$. In the case of entropy calibration, this is the opposite ($\mu_Q>\mu_P$), but the above assumption can be made without loss of generality by switching the sign of $f$ if needed.

For the trust region parameter, note that two models $R,Q$ give a distribution over next tokens only when we fix the context. Thus, we consider the averaged KL divergence: \[
K(\alpha):=K_P(Q^{\alpha},Q):=\E_{c\sim D_P}[\KL{Q^{\alpha}_c}{Q_c}].
\]
The notation emphasizes that contexts are drawn from the reference distribution $P$.

\begin{proposition}
\label{prop:teacher-forced-reward}
Assuming $\mu_P>\mu_0$, calibration has a positive finite minimizer $\alpha_*>0$. Let $\rho^*:=K(\alpha_*)$. For every $\rho\in[0,\rho^*]$, let $\alpha_\rho\in[0,\alpha_*]$ be the unique point satisfying $K(\alpha_\rho)=\rho$. Then $Q^{\alpha_\rho}$ maximizes $\mu_R$ over all models satisfying $K_P(R,Q)\le\rho$. The same parameter $\alpha_\rho$ minimizes $\ell(\alpha)$ over the next-token exponential-tilt family subject to $K(\alpha)\le\rho$.
\end{proposition}
\begin{proof}

Define $A(\alpha):=\E_{c\sim D_P}[\log Z_c(\alpha)]$. Expanding the next-token tilt gives $\ell(\alpha)=\ell(0)-\alpha\mu_P+A(\alpha)$ and $K(\alpha)=\alpha\mu_\alpha-A(\alpha)$. Differentiation gives $K'(\alpha)=\alpha\ell''(\alpha)$. Under the assumption $\mu_P>\mu_0$, $K$ is strictly increasing on the positive branch and strictly decreasing on the negative branch as $\alpha$ increases toward zero. Thus $\alpha_\rho$ exists uniquely in $[0,\alpha_*]$.

For $\rho>0$, any model with $K_P(R,Q)\le\rho$ satisfies
\(K_P(R,Q^{\alpha_\rho})=K_P(R,Q)-\alpha\rho\mu_R+A(\alpha_\rho)\). 
The left-hand side is nonnegative, so
\[
\mu_R\le\frac{\rho+A(\alpha_\rho)}{\alpha_\rho}=\mu_{\alpha_\rho}.
\]
This proves reward optimality. Finally, every feasible tilt parameter satisfies $\alpha\le \alpha_\rho\le \alpha_*$, and convexity implies that $\ell$ decreases up to $\alpha_*$. Hence $\alpha_\rho$ also minimizes CE among feasible tilts.
\end{proof}

\subsection{Connection to Full-Sequence Reward}
As we've discussed above, $\mu_R$ measures \textit{next-token} reward, meaning that the reward is given to a single step made by $R$ averaged over trajectories from the reference distribution $P$. The \textit{full-sequence} reward is defined analogously: averaging over trajectories generated by $R$. In particular, for a model $R$ define \[
J(R)=\E_{c_T\sim R}\left[\frac{1}{T}\sum_{t=1}^T f(c_{t-1},y_t) \right]=\E_{c\sim D_R}[\E_{w\sim R_{c}}[f(c,w)]].\]

Define the discrepancy between the full-sequence and next-token rewards by \[b(\alpha):=J(Q^{\alpha})-\mu_\alpha.\] 
Since $J(P)=\mu_P$, the full-sequence reward gap satisfies
\[
J(P)-J(Q^\alpha)=(\mu_P-\mu_\alpha)-b(\alpha).
\]
Next-token calibration shrinks the first term $\mu_P-\mu_{\alpha}$, thus $b(\alpha)$ controls the \textit{transfer} to full-sequence reward matching.

Taking entropy as a leading example, we first orient it in the correct direction by considering \textit{negative} entropy. The work of \citet{val25} shows that base models exhibit $J(P)\gg J(Q)$. Our results show that next-token calibration transfers partially, implying that $b(\alpha)$ must shrink (note it is negative, because we consider negative entropy, so shrinking means closer to $0$). 
\section{Calibration Algorithm}\label{app:fit-alpha}
For completeness, we state the full tilt fitting algorithm we use, that is, finding $\alpha$ for the tilt parameter. As we already discussed in the experiment section, this procedure aims to minimize the log-loss of the tilted model and performs a simple search to find the value of $\alpha$ for which the moment gap is small enough (the estimated gap).

The algorithm relies on an estimate of the \textbf{derivative} of the empirical log loss. We note that the algorithm re-uses random draws, both the uniform numbers $U\in [0,1]$ and base model samples $w\sim Q$, in order to couple the derivative estimates at different values of $\alpha$. This makes the comparisons between values less noisy, by introducing correlation between them. However, other approaches are also possible and potentially better in different aspects. Nonetheless, the best way to improve the confidence and accuracy is by taking more fitting contexts (make $N$ larger).

\begin{algorithm}[H]
\caption{Fit Alpha}\label{alg:fit-alpha}
\begin{algorithmic}[1]
\Require Sampling access to $Q$; statistic $f\ge 0$; bound $B\ge \max_w \sign(\alpha_*)\cdot f(c,w)$ for all $c$; calibration pairs $(c^{(i)},y^{(i)})_{i=1}^{N}$ from the reference distribution; samples per context $S$; magnitude upper bound $\beta\ge |\alpha_*|$; tolerance $\tau\ge 0$.

\Ensure A tilt $\hat\alpha$ and its estimated moment error.

\State {$\hat\mu_P \gets \frac{1}{N}\sum_{i=1}^{N} f\big(c^{(i)},y^{(i)}\big)$}
\State{Set $M\gets 4$.}\Comment{This is a constant that can be changed, we chose 4.}
\For{$i=1,\dots,N$}
    \State {Draw $w_{i,1},\dots,w_{i,MS}\sim Q_{c^{(i)}}$ i.i.d. and set $v_{i,s}\gets f(c^{(i)},w_{i,s})$.}
    \State{Draw $U_{i,1},\dots ,U_{i,MS}\sim \Unif([0,1])$ i.i.d. and set $u_{i,s}\gets \log U_{i,s}$.}
    \State{Define pool $i$, $\cP_i\gets \left\{ (u_{i,s}, v_{i,s})\mid \forall 1\le s\le MS\right\}$.}  \Comment{Total of $MS$ pairs.}
    
\EndFor
\State{Set $\alpha\gets 0$, $a\gets \min\{0,\sign(\alpha_*)\cdot \beta\}$, $b\gets \max\{0,\sign(\alpha_*)\cdot \beta\}$, $\tilde{\ell}'(0)\gets \infty$.}
\While{$|\tilde{\ell}'(\alpha)|> \tau$}
  \State {$\alpha \gets (a+b)/2$}
  \For{$i=1,\dots,N$}
    \State{Compute $\cP_i(\alpha)\gets \left\{(u,v)\in \cP_i\mid u\le \alpha \cdot (v-\sign(\alpha_*) \cdot B)\right\}$.}
    \While{$|\cP_i(\alpha)|<S$}
        \State{Draw a new batch of $MS$ tokens from $Q_{c^{(i)}}$ and $MS$ uniform values and extend pool $i$ with the new batch.}
        \State{Recompute $\cP_i(\alpha)$ after extending with the new batch.}
    \EndWhile
    \State{Let $J_i(\alpha)$ denote the first $S$ elements of $\cP_i(\alpha)$.}
  \EndFor
  \State{Set $\tilde{\ell}'(\alpha)=\frac{1}{NS}\sum_{i=1}^N\sum_{s\in J_i(\alpha)} v_{i,s} - \hat{\mu}_P$.} \Comment{estimates $\ell'(\alpha)=\mu_\alpha-\mu_P$}
  
  \If{$\tilde\ell'(\alpha)>0$} \State $b\gets\alpha$ \Else \State $a\gets\alpha$ \EndIf
\EndWhile
\State \Return $\hat\alpha\gets\alpha$ and $|\tilde\ell'(\hat\alpha)|$
\end{algorithmic}
\end{algorithm}

In our runs we took $N=10,000, S=4$ and used the fact that entropy miscalibration results in $\alpha_*<0$. We took the bound $\beta=1$, as we assume the tilting parameter won't be larger in magnitude (this can be doubled if needed).

\section{Tilting Beyond the Fitted Tilt}\label{app:sweep}
\begin{figure}[h]\centering
\includegraphics[width=\linewidth]{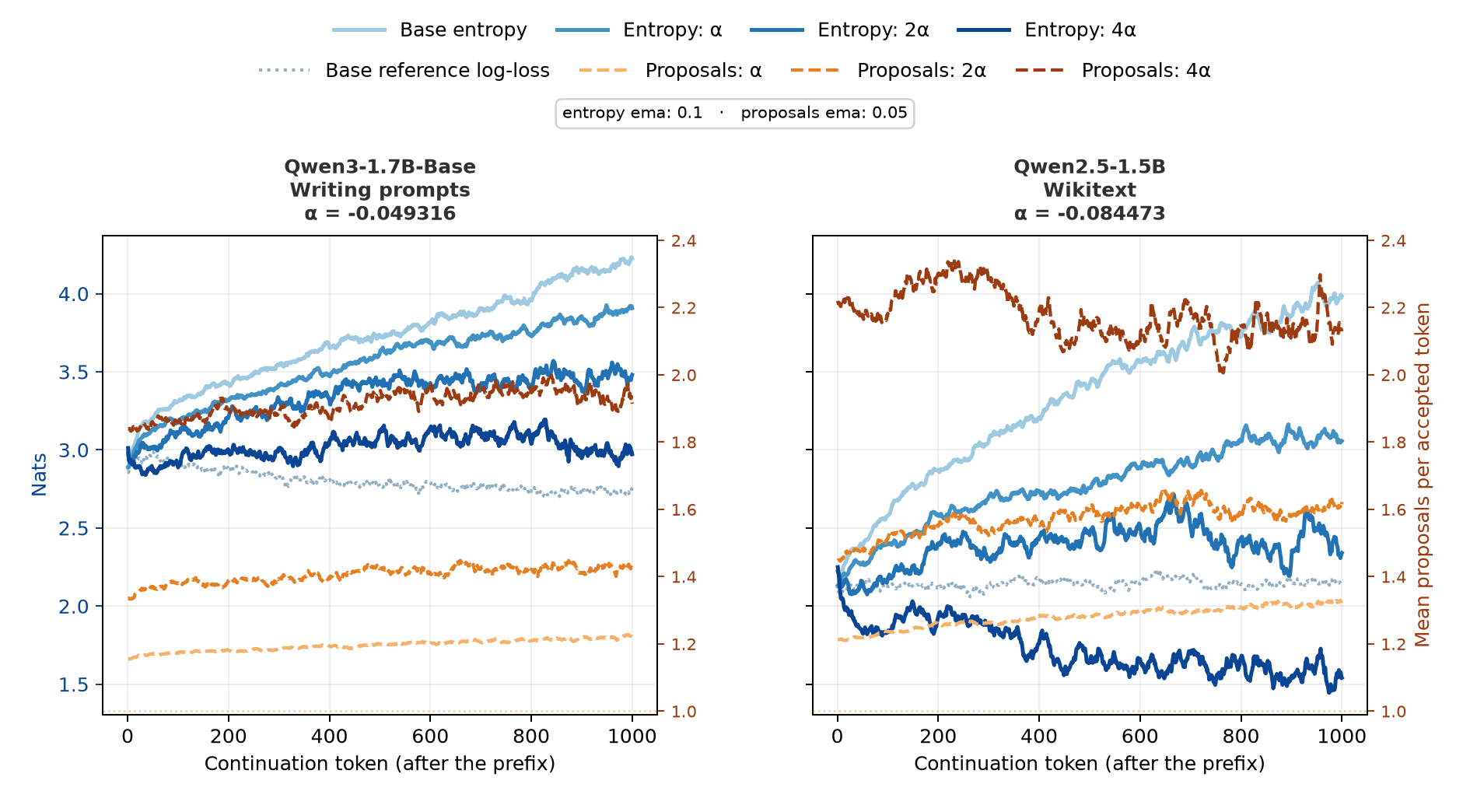}
\caption{Tilt sweep. Solid: entropy along the generation (left axis). Dashed: mean proposals per accepted token (right axis). Dotted: the base model's log-loss on the reference continuations. Averages over 1{,}000 trajectories for the base model and $\alpha$, and 250 for $2\alpha$ and $4\alpha$.}
\label{fig:sweep}
\end{figure}

To visualize and test the effect of overshooting the tilting parameter, we run the same experiment on a sweep of tilt values. Let $\alpha$ denote the tilt parameter chosen by the calibration step. We run the experiment with $R\in \{Q,Q^{\alpha},Q^{2\alpha},Q^{4\alpha}\}$. We run this for Qwen3-1.7B on \WP, where $\alpha=-0.0493$, and for Qwen2.5-1.5B on \wiki, where $\alpha=-0.0845$. For $Q,Q^{\alpha}$ we use the statistics computed on 1000 trajectories from previous experiments (see \autoref{sec:experiments}), and for $2\alpha,4\alpha$ we generate 250 new trajectories. We compute held-out NLL and Brier scores as before.
The results are shown in \autoref{fig:sweep} and \autoref{tab:sweep}.

\begin{table}[h]\centering\small
\begin{tabular}{llccccc}
\toprule
Model & Tilt & NLL & $\Delta$ NLL from best & Brier & Entropy & Proposals \\
\midrule
Q3-1.7B   & Base        & 2.8513 & + 0.0023 & 0.7246 & 3.64  & 1\\
             & $\alpha$  & \textbf{2.8490} & - & 0.7247 & 3.49  & 1.19\\
             & $2\alpha$ & 2.8497 & +0.0007 & 0.7252 & 3.31 & 1.40\\
             & $4\alpha$ & 2.8602 & +0.0112 & 0.7279 & 3.00 & 1.90\\
\midrule
Q2.5-1.5B & Base        & 2.1296 & + 0.0039 & 0.5930 & 3.15 & 1\\
             & $\alpha$  & \textbf{2.1257} & - & 0.5932 & 2.68  & 1.27\\
             & $2\alpha$ & 2.1290 & +0.0033 & 0.5948 & 2.35 & 1.56\\
             & $4\alpha$ & 2.1569 & +0.0312 & 0.6022 & 1.76 & 2.19\\
\bottomrule
\end{tabular}
\caption{Tilt sweep. NLL and Brier score on held-out text. Entropy is average next-token entropy. Proposals is average proposals per accepted token.}
\label{tab:sweep}
\end{table}

We observe that held-out NLL is lowest for $\alpha$ in both models. Larger tilts close more of the gap between entropy and NLL, thus promoting full-sequence calibration, mostly by reducing entropy (and slightly increasing NLL). Doubling the tilt in both cases produces a model with better NLL compared to the base model. At $4\alpha$, we see a clear increase in NLL, exceeding the base model, and a large decrease in entropy (so much that Qwen2.5-1.5B overshoots and has average entropy lower than NLL). Finally, we note that the proposal count grows more slowly than we would expect if the entropy levels were constant. We hypothesize that tilted generation guides the model into lower-entropy states, where rejection rates are lower.

\end{document}